\documentclass[letterpaper]{article} 
\usepackage[ccby]{aaai2027}  
\usepackage[hyphens]{url}  
\usepackage{graphicx} 
\usepackage{natbib}  
\usepackage{caption} 
\usepackage{booktabs}
\usepackage{amsmath}
\usepackage{amssymb}
\title{Utility-Aware Adaptive Expert Routing for Multimodal Sentiment Analysis}
\author{Haiyang He, Jianwei Zhang, Junfeng Wang, Wenchao Du\thanks{Corresponding author}}
\affiliations{College of Computer Science, Sichuan University, Chengdu 610065, China \\
hehaiyang1@stu.scu.edu.cn, \{zhangjianwei, wangjf, wenchaodu.cs\}@scu.edu.cn
}
\begin{document}

\maketitle

\begin{abstract}
    Multimodal Sentiment Analysis (MSA) aims to understand human emotions by integrating complementary yet heterogeneous modalities. Existing adaptive methods mitigate this heterogeneity by estimating the reliability or uncertainty of each modality to directly guide multimodal fusion, thereby conflating three distinct concepts: predictive uncertainty, relative utility, and fusion weights. To leverage their distinct roles in the decision-making process, we present Utility-aware Adaptive Expert Routing (UAER), a hierarchical framework that models these quantities separately with three corresponding components: Modality-Group Probabilistic Experts (MPE), Utility-Aware Router (UAR), and Preference-to-Fusion Calibration (PFC). More specifically, aleatoric and epistemic uncertainties are quantified by MPE, serving as auxiliary inputs to UAR rather than direct learning objectives. As an alternative supervisory signal for UAR routing, we introduce relative utility estimated via out-of-fold (OOF) cross-fitting to alleviate optimistic bias. As routing alone cannot guarantee prediction performance, the final fusion weights are calibrated by PFC while preserving the ordering of preference scores obtained by UAR. Comprehensive experiments on CMU-MOSI, CMU-MOSEI, and CH-SIMS demonstrate that UAER achieves state-of-the-art MAE scores of 0.6817, 0.5079, and 0.3503, respectively, while delivering transparent, sample-wise attribution of routing behavior. Code is available at https://github.com/And-Ocean/UAER.
\end{abstract}


\section{Introduction}
Multimodal Sentiment Analysis (MSA) integrates linguistic, acoustic, and visual evidence to infer sentiment polarity and intensity from videos \cite{soleymani2017survey,gandhi2023multimodal,das2023multimodal}. Early studies \cite{zadeh-etal-2017-tensor,liu2018efficient,tsai2019multimodal} formulated MSA primarily as a representation learning problem, in which modalities were learned in a joint representation space to encode cross-modal interactions. Subsequent work \cite{hazarika2020misa,han2021improving,yu2021learning} retained this basic premise and focused on more discriminative joint representation by preserving sentiment-relevant information while reducing cross-modal redundancy and conflict. With the rise of pretrained language models, MSA became increasingly language-centered as text provides the most direct sentiment semantics, while acoustic or visual cues provide auxiliary information \cite{rahman2020integrating,zhang2023learning,wang2025dlf}. Together, these studies establish a clear progression from generic cross-modal interaction to task-oriented, language-centered representation fusion. However, they still model individual modalities inside a jointly learned representation, leaving two sample-wise questions implicit: \textit{1) how reliable is each modality}, and \textit{2) how much does each modality contribute to the prediction}?

\begin{figure}[t]
    \centering
    \includegraphics[width=\columnwidth]{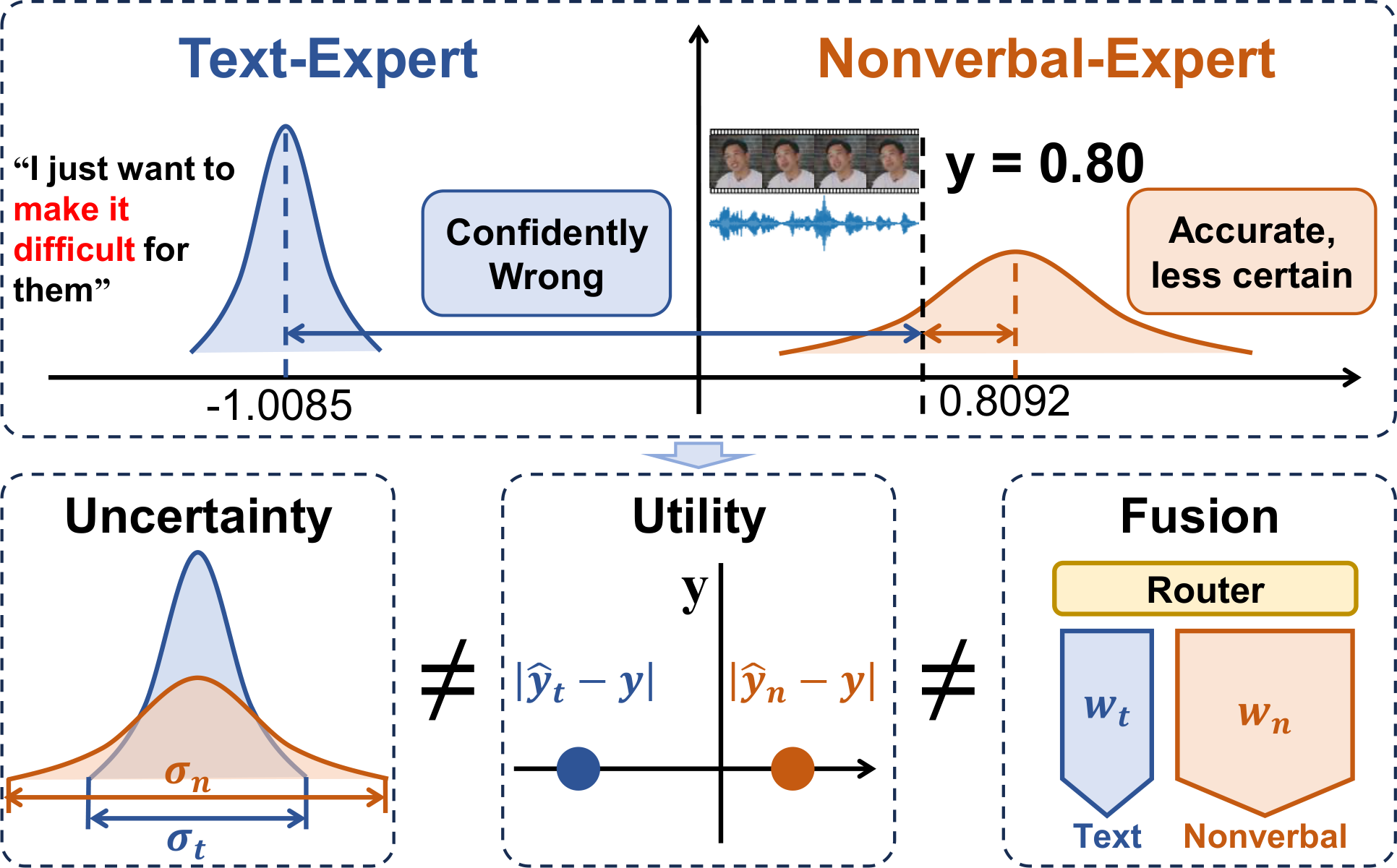}
    \caption{Uncertainty \textit{vs.} Relative Utility. Predictive uncertainty, relative expert utility, and the fusion weight are distinct quantities. A confident predictive distribution from the Text-Expert can remain biased, while a Nonverbal-Expert may be less certain yet closer to the target.}
    \label{fig:motivation}
\end{figure}

Recent work has begun to address the first issue by explicitly modeling heterogeneous quality, noise, and reliability across modalities \cite{zhang2023provable,gao2024embracing,gao2024enhanced}. A common strategy is to exploit these signals to modulate representation learning and multimodal fusion~\cite{zhang2023provable,gao2024embracing,jiang2026cica}. This strategy has also been extended to the Mixture-of-Experts (MoE) framework, where quality- or uncertainty-aware routers weight experts according to the condition of each input \cite{gao2024enhanced,zhu2026qa}. Compared with fixed fusion, such mechanisms can adapt to noisy, missing, or degraded modalities. Nevertheless, their adaptability is primarily driven by the quality or uncertainty of modalities, rather than by the relative task performance of experts on the current sample, which leaves the second question unsolved.

The above paradigm implicitly assumes predictive uncertainty acts as a confidence prior for task error and, accordingly, can be directly transformed into a fusion weight to steer cross-modality fusion. Nevertheless, neither of these premises is guaranteed to hold. First, uncertainty quantifies the dispersion of an expert's predictive distribution and reflects the expert's own certainty over its predictions. Second, it does not measure prediction error with respect to the ground-truth target. As presented in Fig.~\ref{fig:motivation}, the Text-Expert might yield a narrow yet biased predictive distribution, while the less confident Nonverbal-Expert could deliver outputs closer to the target. For this reason, rather than relying solely on uncertainty as the confidence metric, we propose a new concept termed Relative Utility. It represents the sample-level task advantage of one expert over another, quantified via their relative task losses. Relative utility enables us to recognize which expert performs better for a given sample, yet it fails to capture the exact magnitude of this advantage or the position of the target relative to both experts’ predictions. Consequently, it cannot directly derive the fusion weight, i.e., the continuous coefficient optimized to minimize regression error. Simply speaking, uncertainty captures how confident an individual expert is; relative utility identifies which expert offers greater usefulness for the current sample; fusion weight controls the strength with which different expert predictions are combined.

To this end, we propose UAER, a Utility-aware Adaptive Expert Routing framework that separately models predictive uncertainty, relative utility, and fusion weights. Building on the observation that uncertainty does not directly indicate predictive performance but provides valuable auxiliary signals for adaptive routing, we first construct Modality-Group Probabilistic Experts (MPE) to produce sentiment predictions alongside aleatoric and epistemic uncertainty estimates. As discussed above, relative utility is better suited than uncertainty for characterizing the sample-wise advantage of each expert prediction by MPE. Thus, we explicitly quantify relative utility via out-of-fold (OOF) cross-fitting to mitigate the optimistic bias of in-sample estimation. Supervised by this relative-utility target, Utility-Aware Router (UAR) learns a preference score reflecting the relative advantage between experts, while taking uncertainties obtained by MPE only as complementary inputs. However, preference scores alone are insufficient for prediction, as they only indicate expert preference without directly determining the fusion strength. Therefore, we further propose Preference-to-Fusion Calibration (PFC), which maps these preference scores to fusion weights and calibrates the output scale, enabling uncertainty and relative utility to contribute to the final sentiment prediction.

Our main contributions are summarized as follows:
\begin{itemize}
    \item We decouple predictive uncertainty, relative utility, and fusion weights to infer reliable sentiment polarity and intensity, and propose a novel Utility-aware Adaptive Expert Routing (UAER) framework, which learns expert routing from sample-specific relative utility instead of modality uncertainty.
    \item We integrate Modality-Group Probabilistic Experts (MPE), Utility-Aware Router (UAR), and Preference-to-Fusion Calibration (PFC) into a unified adaptive architecture to build a more reliable MSA model.
    \item Extensive experiments on CMU-MOSI, CMU-MOSEI, and CH-SIMS show that UAER achieves state-of-the-art MAE and Pearson correlation. Ablation studies further validate the effectiveness of the framework.
\end{itemize}

\begin{figure*}[t]
    \centering
    \includegraphics[width=\textwidth]{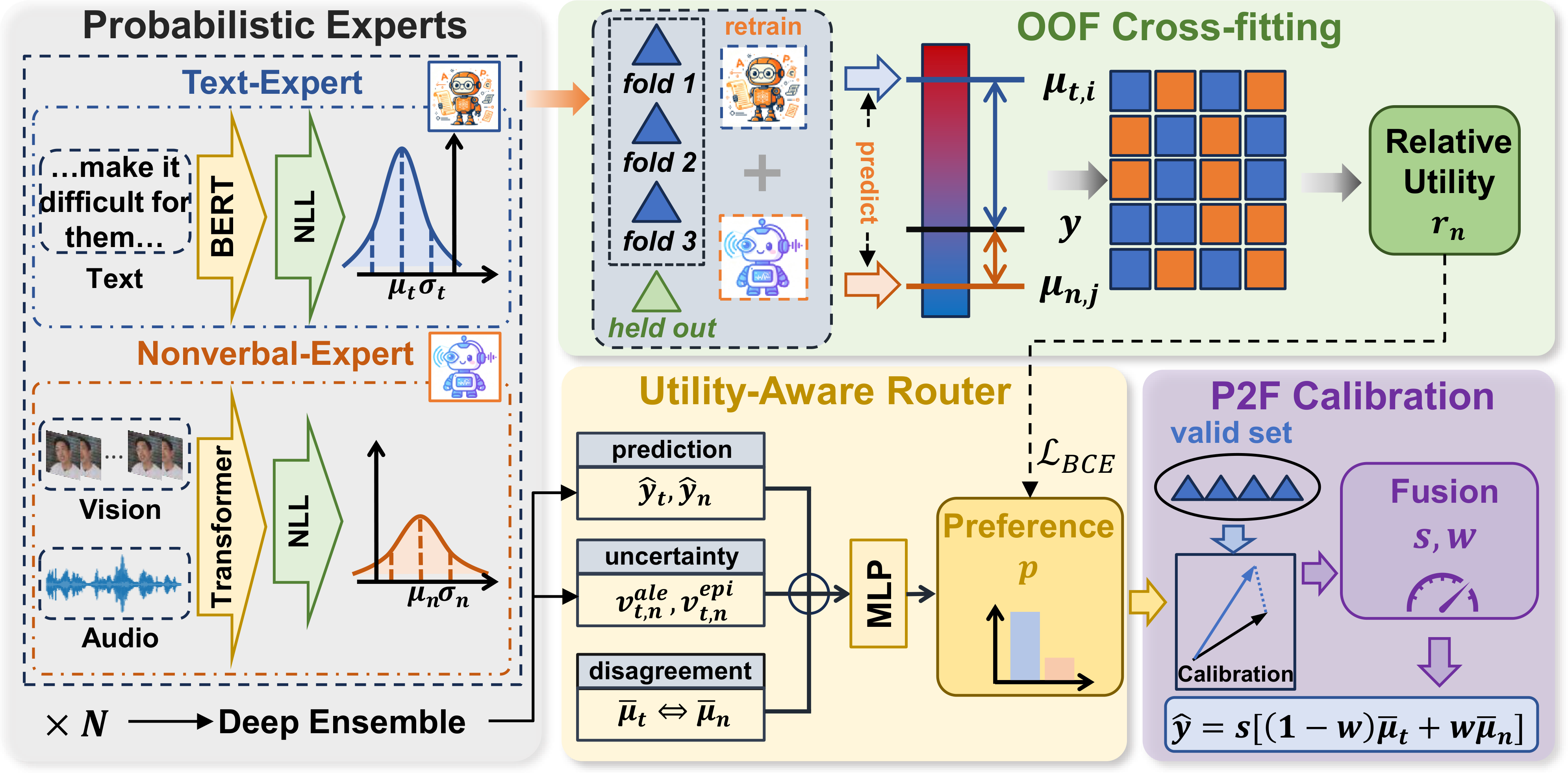}
    \caption{The overview of UAER. Probabilistic text and nonverbal experts produce predictions and uncertainty estimates as UAR's inputs. Subsequently, OOF cross-fitting derives relative utility to guide expert preference learning, whereas PFC calibrates it into the final fusion weight and output scale.}
    \label{fig:framework}
\end{figure*}

\section{Related Work}
\subsection{Multimodal Sentiment Analysis}
Existing work on multimodal sentiment analysis has largely centered on representation fusion \cite{ngiam2011multimodal,andrew2013deep,baltrusaitis2019multimodal}, mapping heterogeneous modalities into a shared embedding space. Early interaction-oriented approaches explicitly modeled cross-modal dependencies: TFN~\cite{zadeh-etal-2017-tensor} captured intra- and inter-modal interactions via high-order tensor fusion, and LMF~\cite{liu2018efficient} preserved such interactions at lower computational cost. Following Transformer designs~\cite{vaswani2017attention}, MulT~\cite{tsai2019multimodal} enabled selective information exchange across unaligned temporal streams. Representation-learning methods~\cite{hazarika2020misa,han2021improving,yu2021learning} further sought fused embeddings that retain both cross-modal commonality and modality-specific sentiment cues. For instance, MISA~\cite{hazarika2020misa} adopted an explicit shared–private architecture, while MMIM~\cite{han2021improving} prioritized preserving task-relevant information during fusion. More recently, language-centered approaches~\cite{rahman2020integrating,zhang2023learning,wang2025dlf} leverage pretrained language models, treating text as the primary modality and nonverbal signals as supplementary conditioning. These lines of work motivate UAER by acknowledging the inherent asymmetry between text and nonverbal modalities. Still, nearly all of them perform sentiment inference from a unified joint representation, neglecting the distinct task-wise contributions of individual modalities.

\subsection{Uncertainty-Guided Multimodal Learning}
Uncertainty modeling enables sample-adaptive multimodal fusion according to modality quality. Probabilistic quantification approaches \cite{kendall2017uncertainties,lakshminarayanan2017simple,sensoy2018evidential,amini2020deep} separate aleatoric uncertainty from data ambiguity and epistemic uncertainty from model variance. Along this line, QMF \cite{zhang2023provable} leveraged modality quality for dynamic fusion, and EAU \cite{gao2024embracing} embedded unimodal aleatoric uncertainty into representation learning before fusion. Such sample-dependent quality variation also underpins Mixture-of-Experts (MoE) fusion \cite{jacobs1991adaptive}, which shifts adaptive fusion toward expert assignment: EUAR \cite{gao2024enhanced} estimated expert-level uncertainty to route samples toward more reliable predictions; QA-MoE \cite{zhu2026qa} generalized this scheme from discrete corruption to continuous reliability; MRUF \cite{ma2026mruf} derived utterance-wise modality importance via leave-one-out error and refined gating with inverse-variance weighting. Nevertheless, these methods conflate task utility and uncertainty within a single fusion rule. A key limitation remains: uncertainty does not identify the expert with lower task loss, nor does it yield regression-optimal fusion weights. UAER addresses this gap by learning relative utility from out-of-fold expert losses, keeping uncertainty as auxiliary evidence, and calibrating learned preferences into final fusion weights.

\section{Methodology}
Given text $x_t$, audio $x_a$, vision $x_v$, and a continuous sentiment label $y\in\mathbb{R}$, we formulate MSA as a regression task to learn a predictor $f(x_t,x_a,x_v)$ that minimizes the error between $\hat{y}=f(x_t,x_a,x_v)$ and $y$. Fig.~\ref{fig:framework} illustrates the overall framework of UAER, which contains three core modules: Modality-Group Probabilistic Experts (MPE), Utility-Aware Router (UAR), and Preference-to-Fusion Calibration (PFC). MPE first trains independent Text and Nonverbal experts to provide sentiment predictions $\hat{y}_g$ together with aleatoric and epistemic uncertainty ($v^{ale}_g,v^{epi}_g$). To mitigate overconfident estimates, the Out-of-Fold (OOF) cross-fitting strategy is used to obtain the relative utility $r_n$ of the two experts for each training sample. Supervised by relative utility, the UAR module produces an expert preference score $p$ from uncertainty estimates and prediction disagreement. Considering this preference does not reflect the required regression correction, validation-only PFC maps $p$ to fusion weight $w$ and output scale $s$ for the final regression fusion.

\subsection{Modality-Group Probabilistic Experts}
Modal heterogeneity lies in both divergent representation structures and sample-dependent reliability and uncertainty. To tackle the structural discrepancy, we build modality-specific expert networks to leverage unique representational strengths of each modality. For sample-varying uncertainty, we adopt probabilistic modeling to explicitly quantify aleatoric and epistemic uncertainties, yielding auxiliary signals for adaptive prediction. These components form our Modality-Group Probabilistic Experts (MPE) module.

Prior studies \cite{sun2020learning,zhang2023learning} consistently find language to be the dominant modality in MSA, as text features often outperform nonverbal features. In contrast, audio and vision provide complementary cues but may also contain irrelevant or conflicting information. Therefore, we group audio and vision as nonverbal modalities and construct two independent experts: a Text-Expert with input $x_t$ and a Nonverbal-Expert with input $x_n=(x_a,x_v)$. For expert group $g\in\{t,n\}$ and seed $s$, the expert predicts a heteroscedastic Gaussian distribution,
\begin{equation}
p_{g,s}(Y\mid x_g)=\mathcal{N}(\mu_{g,s},\sigma_{g,s}^{2}), \: \log\sigma_{g,s}^{2}\in[\rho_{\min},\rho_{\max}],
\label{eq:expert_distribution}
\end{equation}
where finite bounds $\rho_{\min}<\rho_{\max}$ keep the variance parameterization conditioned. We use the conditional mean as the expert point prediction, $\hat{y}_{g,s}=\mathbb{E}_{p_{g,s}}[Y\mid x_g]=\mu_{g,s}$, following standard heteroscedastic regression practice \cite{kendall2017uncertainties,lakshminarayanan2017simple}. Beyond simple task loss, we optimize the prediction with Huber loss and jointly learn its variance through Gaussian negative log-likelihood (NLL) \cite{kendall2017uncertainties},
\begin{equation}
\begin{split}
\mathcal{L}_{\mathrm{exp}}={}&\mathcal{L}_{\mathrm{Huber}}(\mu,y)\\
&+\lambda_{\mathrm{nll}}\Bigl[\frac{(y-\mu)^2}{2\exp(\log\sigma^2)}+\frac{1}{2}\log\sigma^2\Bigr].
\end{split}
\label{eq:expert_objective}
\end{equation}
With this joint loss, each expert outputs sentiment predictions and estimates aleatoric uncertainty through the learned Gaussian distribution.

We fine-tune BERT \cite{devlin2019bert} and map its pooled features to distinct prediction and aleatoric uncertainty heads for the Text-Expert. The Nonverbal-Expert takes acoustic and visual features, projects them to a shared space, and models temporal interactions via a two-layer pre-norm Transformer encoder \cite{vaswani2017attention}. After pooling nonverbal representations, we feed them into two prediction heads identical to those of the Text-Expert.

Each expert is trained with $S_g$ different random seeds and aggregated through deep ensemble \cite{lakshminarayanan2017simple}. Besides retaining the point prediction of each seed, the expert records the mean of their predictive means $\bar{\mu}_g$ and two uncertainty variances,
\begin{equation}
\begin{aligned}
\bar{\mu}_g&=S_g^{-1}\sum_{s=1}^{S_g}\mu_{g,s},\\
v_g^{\mathrm{ale}}&=S_g^{-1}\sum_{s=1}^{S_g}\sigma_{g,s}^{2},
\quad v_g^{\mathrm{epi}}=\operatorname{Var}_{s}(\hat{y}_{g,s}).
\end{aligned}
\label{eq:ensemble_statistics}
\end{equation}
The ensemble point prediction is the mean of the resulting equal-weight Gaussian mixture, $\hat{y}_g=\mathbb{E}_{p_g}[Y\mid x_g]=\bar{\mu}_g$, where $p_g(Y\mid x_g)=S_g^{-1}\sum_s p_{g,s}(Y\mid x_g)$. The aleatoric uncertainty $v_g^{\mathrm{ale}}$ characterizes the mean predicted variance, whereas the epistemic uncertainty $v_g^{\mathrm{epi}}$ measures disagreement among experts of independent seeds.
 
MPE decouples utility-aware routing (UAR) from heterogeneous cross-modal interactions, which eliminates conflicts and disturbances arising from direct fusion.

\subsection{Utility-Aware Router}
Given MPE outputs, a naive routing approach feeds text and nonverbal experts' predictions and uncertainty estimates into a router to directly optimize preference scores using task labels. Nevertheless, this strategy suffers two limitations. First, expert reliability varies per sample, yet joint optimization may ignore such sample-wise discrepancies and reduce adaptive routing to nearly fixed preferences. Second, evaluating experts on training samples used for parameter optimization yields overoptimistic utility estimates, biasing routing toward the generally stronger textual expert. To tackle these issues, we further devise the Utility-Aware Router (UAR), which explicitly models both experts' relative utility as the routing objective and adopts out-of-fold (OOF) cross-fitting to alleviate optimistic estimation bias.

To do so, we split the training set into $K$ disjoint folds. Each expert seed is trained on $K-1$ folds to predict samples from the held-out fold. Concatenating all held-out outputs forms the OOF prediction set, where each sample is predicted by an unseen expert. We then train final experts on the full training set for validation and test inference. Based on the OOF prediction set, we derive relative utility by comparing the sample-wise task losses of the two experts. For text seed $i$, nonverbal seed $j$, and tie tolerance $\epsilon$, we define the pair indicator $d_{ij}$ and the nonverbal-win indicator $z_{ij}$ as
\begin{equation}
	\begin{aligned}
	d_{ij} &= \mathbf{1}\!\left(\left|\ell(\hat{y}_{t,i},y)-\ell(\hat{y}_{n,j},y)\right|>\epsilon\right),\\
	z_{ij} &= \mathbf{1}\!\left(\ell(\hat{y}_{n,j},y)+\epsilon<\ell(\hat{y}_{t,i},y)\right),
	\end{aligned}
\end{equation}
where $\ell$ denotes the task loss. Let $D=\sum_{i,j}d_{ij}$ denote the number of decisive pairs. For samples with $D>0$, the cross-fitted relative-utility target is defined as
\begin{equation}
r_n=\frac{\sum_{i,j}z_{ij}}{\sum_{i,j}d_{ij}}.
\label{eq:utility_target}
\end{equation}
Samples with $D=0$ are excluded from relative-utility supervision instead of being assigned to any expert. Here, $r_n$ quantifies the fraction of OOF pairs where the Nonverbal-Expert outperforms the Text-Expert in regression. The win fraction reflects relative utility by measuring how consistently one group wins across seed pairs, rather than individual uncertainty or reliability of each expert. Supervised by this relative utility $r_n$, the router converts expert output into a sample-wise preference score. Specifically, it combines the ensemble predictions, aleatoric and epistemic variances, the absolute prediction disagreement, and a polarity-conflict indicator of both experts:
\begin{equation}
\begin{split}
\mathbf{g}(x)=\big[&\hat{y}_t,\hat{y}_{n},v_t^{\mathrm{ale}},v_t^{\mathrm{epi}},
v_{n}^{\mathrm{ale}},v_{n}^{\mathrm{epi}},\\
&|\hat{y}_t-\hat{y}_{n}|,
\mathbf{1}\!\left(\operatorname{sgn}(\hat{y}_t)\neq\operatorname{sgn}(\hat{y}_{n})\right)\big].
\end{split}
\label{eq:router_features}
\end{equation}
We standardize these features using OOF-training statistics and feed them to a two-layer MLP with LayerNorm, GELU activations, and dropout. This results in the utility-informed preference score $p$ for the Nonverbal-Expert.

We optimize the router against the cross-fitted relative-utility target with a Binary Cross-Entropy (BCE) loss:
\begin{equation}
\mathcal{L}_{uti}=\operatorname{BCE}(p,r_n).
\label{eq:router_objective}
\end{equation}
Here the optimal pointwise BCE solution satisfies $p^\star(\mathbf{g})=\mathbb{E}[r_n\mid\mathbf{g}]$. Hence, $p$ estimates only pairwise preference and is not optimized as a regression mixture coefficient.

\begin{table*}[t]
\centering
\small
\setlength{\tabcolsep}{5pt}
\begin{tabular}{lccccc ccccc}
\toprule
& \multicolumn{5}{c}{CMU-MOSI} & \multicolumn{5}{c}{CMU-MOSEI} \\
\cmidrule(lr){2-6}\cmidrule(lr){7-11}
Method & \textbf{MAE} $\downarrow$ & \textbf{Corr} $\uparrow$ & Acc-2 $\uparrow$ & Acc-7 $\uparrow$ & F1 $\uparrow$ & \textbf{MAE} $\downarrow$ & \textbf{Corr} $\uparrow$ & Acc-2 $\uparrow$ & Acc-7 $\uparrow$ & F1 $\uparrow$ \\
\midrule
TFN$^*$      & 0.9473 & 0.6733 & 77.99/79.08 & 34.46 & 77.95/79.11 & 0.5726 & 0.7141 & 78.50/81.89 & 51.60 & 78.96/81.74 \\
LMF$^*$      & 0.9504 & 0.6510 & 77.90/79.18 & 33.82 & 77.80/79.15 & 0.5757 & 0.7169 & 80.54/83.48 & 51.59 & 80.94/83.36 \\
MulT$^*$     & 0.8799 & 0.7022 & 79.71/80.98 & 36.91 & 79.63/80.95 & 0.5593 & 0.7331 & 81.15/84.63 & 52.84 & 81.56/84.52 \\
MAG-BERT$^\dagger$ & 0.7270 & 0.7810 & --/84.43 & 43.62 & --/84.61 & 0.5430 & 0.7550 & --/84.82 & 52.67 & --/84.71 \\
MISA$^*$     & 0.7765 & 0.7781 & 81.84/83.54 & 41.37 & 81.82/83.58 & 0.5575 & 0.7515 & 80.67/84.67 & 52.05 & 81.12/84.66 \\
Self-MM$^\dagger$  & 0.7190 & 0.7940 & 82.54/84.45 & 45.56 & 82.46/84.44 & 0.5350 & 0.7610 & 82.09/84.76 & 53.65 & 82.43/84.67 \\
ALMT$^\dagger$     & 0.7380 & 0.7760 & 83.24/85.37 & 44.75 & 83.41/85.46 & 0.5340 & 0.7710 & 82.34/85.94 & 53.32 & 81.85/85.93 \\
KuDA     & 0.7050 & 0.7950 & \textbf{84.40}/\underline{86.43} & 47.08 & \textbf{84.48}/\underline{86.46} & 0.5290 & 0.7760 & \underline{83.26}/86.46 & 52.89 & \underline{82.97}/\underline{86.59} \\
DLF      & 0.7310 & 0.7810 & --/85.06 & 47.08 & --/85.04 & 0.5360 & 0.7640 & --/85.42 & 53.90 & --/85.27 \\
DEVA$^\dagger$     & 0.7300 & 0.7870 & \textbf{84.40}/86.29 & 46.32 & \textbf{84.48}/86.30 & 0.5410 & 0.7690 & \underline{83.26}/86.13 & 52.26 & 82.93/86.21 \\
TSD      & \underline{0.6910} & -- & --/\textbf{86.50} & \textbf{49.00} & --/\textbf{86.60} & 0.5250 & -- & --/86.20 & 54.60 & --/86.20 \\
MRUF & 0.7010 & -- & --/84.40 & 46.50 & --/84.30 & 0.5380 & -- & --/84.50 & 52.70 & --/84.40 \\
DashFusion & 0.7090 & 0.7960 & \underline{84.26}/85.82 & 45.63 & \underline{84.17}/85.78 & \underline{0.5240} & \underline{0.7840} & 82.27/86.30 & 53.12 & 82.70/86.24 \\
DecAlign & 0.7350 & \underline{0.8110} & --/85.75 & 45.07 & --/85.82 & 0.5430 & 0.7680 & --/\underline{86.48} & \underline{55.02} & --/86.07 \\
\textbf{UAER} & \textbf{0.6817} & \textbf{0.8147} & 82.65/84.60 & \underline{47.52} & 82.58/84.59 & \textbf{0.5079} & \textbf{0.7943} & \textbf{83.53}/\textbf{87.11} & \textbf{55.76} & \textbf{83.89}/\textbf{87.05} \\
\bottomrule
\end{tabular}
\caption{Comparison on CMU-MOSI and CMU-MOSEI. For Acc-2 and F1, paired values include/exclude zero labels, respectively. Results marked $^*$ are from M-SENA \cite{mao2022msena}, and those marked $^\dagger$ are from DEVA \cite{wu2025enriching}. Other baseline results are from their original papers. Best results are \textbf{bold} and second-best results are \underline{underlined}.}
\label{tab:mosi_mosei_results}
\end{table*}

\subsection{Preference-to-Fusion Calibration}
The preference score $p$ from UAR represents expert relative utility during inference yet cannot directly serve as the fusion weight for merging expert predictions. Though relative utility is calculated using ground-truth $y$, UAR is not optimized toward the task objective, while the optimal fusion weight $w^\star(p)$ is defined as:
\begin{equation}
w^\star(p)=\arg\min_{w\in[0,1]}
\mathbb{E}\!\left[\ell\!\left((1-w)\hat{y}_t+w\hat{y}_{n},Y\right)\mid p\right].
\label{eq:fusion_objective}
\end{equation}
To bridge this gap, we propose Preference-to-Fusion Calibration (PFC), which calibrates preference scores into fusion weights by directly optimizing the task error on the validation set. PFC fits a monotone map from preference to fusion weight on the validation set:

\begin{equation}
w=\operatorname{sigmoid}\!\left(a\,\operatorname{logit}(p)+b\right), \qquad a>0.
\label{eq:routing_calibration}
\end{equation}
Here the parameters $a$ and $b$ minimize the validation MAE of $(1-w)\hat{y}_t+w\hat{y}_{n}$. We further adjust the overall prediction magnitude through a scaling factor $s$:
\begin{equation}
\hat{y}=s\left[(1-w)\hat{y}_t+w\hat{y}_{n}\right],
\label{eq:final_action}
\end{equation}
where $w$ is the calibrated fusion weight and $s$ is an output scale. The monotone map preserves the preference ordering encoded by $p$, while validation-only calibration adapts its offset, sharpness, and output scale to the final expert predictions without changing the learning objective of $p$.

\section{Experiments}

\subsection{Experimental Setup}
\noindent\textbf{Datasets.} CMU-MOSI contains opinion-level online video clips annotated with sentiment intensity from $-3$ to $3$ \cite{zadeh2016multimodal}. CMU-MOSEI extends this setting to a larger and more diverse collection of YouTube segments from more than 1,000 speakers and 250 topics, with sentiment annotations on the same scale \cite{zadeh2018multimodal}. CH-SIMS provides 2,281 Chinese video segments with annotations on a sentiment scale from $-1$ to $1$ \cite{yu2020ch}.

\noindent\textbf{Evaluation Metrics.} Following standard evaluation protocols \cite{mao2022msena}, we adopt mean absolute error (MAE) and Pearson correlation (Corr) to assess regression performance. On CMU-MOSI and CMU-MOSEI, we further report seven-class accuracy (Acc-7), binary accuracy (Acc-2) and binary F1. For CH-SIMS with five-level sentiment labels, we report Acc-5, Acc-3, Acc-2 and F1.

\noindent\textbf{Baselines.} We organize the baselines by their primary modeling focus. Interaction-centered fusion methods include TFN~\cite{zadeh-etal-2017-tensor}, LMF~\cite{liu2018efficient}, MulT~\cite{tsai2019multimodal}, and DashFusion~\cite{wen2025dashfusion}. Representation-learning methods include MISA~\cite{hazarika2020misa}, MAG-BERT~\cite{rahman2020integrating}, Self-MM~\cite{yu2021learning}, ALMT~\cite{zhang2023learning}, DLF~\cite{wang2025dlf}, DEVA~\cite{wu2025enriching}, TSD~\cite{meng2026tri}, and DecAlign~\cite{qian2026decalign}. Adaptive fusion methods include KuDA~\cite{feng2024knowledge} and MRUF~\cite{ma2026mruf}.

\begin{table}[t]
\centering
\small
\setlength{\tabcolsep}{2.2pt}
\begin{tabular}{lcccccc}
\toprule
Method & \textbf{MAE} $\downarrow$ & \textbf{Corr} $\uparrow$ & Acc-2 $\uparrow$ & Acc-3 $\uparrow$ & Acc-5 $\uparrow$ & F1 $\uparrow$ \\
\midrule
TFN$^*$     & 0.4322 & 0.5910 & 78.38 & 65.12 & 39.30 & 78.62 \\
LMF$^*$     & 0.4412 & 0.5759 & 77.77 & 64.68 & 40.53 & 77.88 \\
MulT$^*$    & 0.4532 & 0.5641 & 78.56 & 64.77 & 37.94 & 79.66 \\
Self-MM$^\dagger$ & 0.4280 & 0.5900 & 77.64 & 64.68 & 41.76 & 77.85 \\
ALMT$^\dagger$    & 0.4500 & 0.5350 & 78.59 & 64.98 & 40.70 & 78.94 \\
KuDA    & 0.4080 & 0.6130 & \underline{80.74} & 66.52 & 43.54 & 80.71 \\
DEVA$^\dagger$ & 0.4240 & 0.5830 & 79.64 & 65.42 & 43.07 & 80.32 \\
DashFusion & 0.4160 & 0.6010 & 79.21 & 66.82 & \underline{44.24} & 79.39 \\
DecAlign & \underline{0.4030} & \underline{0.6570} & -- & \textbf{88.24} & -- & \underline{81.85} \\
\textbf{UAER} & \textbf{0.3503} & \textbf{0.7308} & \textbf{83.37} & \underline{71.99} & \textbf{44.86} & \textbf{83.70} \\
\bottomrule
\end{tabular}
\caption{Comparison on CH-SIMS. Results marked $^*$ are from M-SENA \cite{mao2022msena}, and those marked $^\dagger$ are from DEVA \cite{wu2025enriching}. Other baseline results are from their original papers. Best results are \textbf{bold} and second-best results are \underline{underlined}.}

\label{tab:sims_results}
\end{table}

\noindent\textbf{Implementation Details.} CMU-MOSI and CMU-MOSEI utilize bert-base-uncased text \cite{devlin2019bert}, COVAREP acoustic \cite{degottex2014covarep}, and FACET visual features \cite{imotions2017facet}. CH-SIMS uses bert-base-chinese text \cite{devlin2019bert}, openSMILE acoustic \cite{eyben2010opensmile}, and OpenFace visual features \cite{baltrusaitis2018openface}. Feature extractors, dimensionality and dataset splits align with baseline methods. We adopt five-fold cross-fitting and average outputs from five separately trained routers for inference. The supplementary material details the training and inference budget, including parameter counts.

\begin{table}[t]
\centering
\small
\setlength{\tabcolsep}{1.05pt}
\begin{tabular}{@{}llcccccc@{}}
\toprule
& & \multicolumn{3}{c}{CH-SIMS} & \multicolumn{3}{c}{CMU-MOSEI} \\
\cmidrule(lr){3-5}\cmidrule(lr){6-8}
Module & Variant & MAE$\downarrow$ & Corr$\uparrow$ & Acc-3$\uparrow$
& MAE$\downarrow$ & Corr$\uparrow$ & Acc-7$\uparrow$ \\
\midrule
 & w/o $\hat{y}$ & 0.3617 & 0.7188 & 71.33 & 0.5087 & 0.7936 & 54.82 \\
 & w/o $v^{ale}$ & 0.3563 & 0.7155 & 70.24 & 0.5081 & 0.7938 & 55.14 \\
MPE & w/o $v^{epi}$ & 0.3609 & 0.7272 & 70.46 & 0.5086 & 0.7942 & 55.63 \\
 & w/o $v^{ale/epi}$ & 0.3637 & 0.7169 & 70.24 & 0.5082 & 0.7939 & 55.48 \\
 & w/o disagr. & 0.3504 & 0.7278 & 71.12 & 0.5080 & 0.7941 & 55.27 \\
\midrule
 & w/o utility & 0.3643 & 0.7298 & 70.24 & 0.5088 & 0.7934 & 54.82 \\
UAR & w/ hard uti. & 0.3540 & 0.7300 & 70.90 & 0.5081 & 0.7938 & 55.52 \\
 & w/o OOF & 0.3581 & 0.7295 & 70.46 & 0.5089 & 0.7934 & 54.77 \\
\midrule
 & w/ fixed & 0.3663 & 0.7245 & 70.68 & 0.5088 & 0.7934 & 54.88 \\
 & w/ mean & 0.3644 & 0.7214 & 68.71 & 0.5312 & 0.7828 & 53.76 \\
PFC & w/o $s$ & 0.3562 & 0.7302 & 71.41 & 0.5083 & 0.7933 & 55.61 \\
 & w/o $w$ & 0.3535 & 0.7290 & 70.24 & 0.5090 & 0.7816 & 55.52 \\
 & w/o PFC & 0.3634 & 0.7287 & 70.97 & 0.5134 & 0.7908 & 55.39 \\
\midrule
 Full & \textbf{w/ all} & \textbf{0.3503} & \textbf{0.7308} & \textbf{71.99}
& \textbf{0.5079} & \textbf{0.7943} & \textbf{55.76} \\
\bottomrule
\end{tabular}
\caption{Ablations of the MPE, UAR, and PFC components on CH-SIMS and CMU-MOSEI. Best results for each metric are in \textbf{bold}.}
\label{tab:unified_ablations}
\end{table}

\subsection{Comparison with the State-of-The-Art}
Table~\ref{tab:mosi_mosei_results} compares UAER against state-of-the-art MSA approaches on CMU-MOSI and CMU-MOSEI. Overall, UAER obtains the best and second best results across most metrics, verifying its strong predictive performance on both benchmarks. Representation-learning approaches outperform fusion-based methods, suggesting explicit modeling of heterogeneous modality representations matters more than complex fusion designs. Our UAER adheres to this idea via MPE, which learns distinct representations for text and nonverbal experts. Powerful baselines include DEVA~\cite{wu2025enriching}, which textualizes nonverbal affective signals for progressive fusion, and TSD~\cite{meng2026tri}, which factorizes shared and private subspaces. Their strong CMU-MOSI classification results confirm the effectiveness of structured modality-specific sentiment modeling. Adaptive fusion methods handle sample-level heterogeneity; KuDA~\cite{feng2024knowledge} delivers competitive performance by dynamically selecting dominant modalities using sentiment knowledge. Compared with these methods, UAER lags slightly on CMU-MOSI classification but attains the best MAE and Corr on both datasets and outperforms all competitors on CMU-MOSEI classification metrics.

Table~\ref{tab:sims_results} further shows that the advantage of UAER on the Chinese benchmark. Considering that CH-SIMS provides higher-quality acoustic and visual signals, which enables our UAER to achieve more significant performance gains. UAER outperforms DecAlign~\cite{qian2026decalign} on all regression and classification metrics except Acc-3, notably achieving lower MAE (0.3503 vs.\ 0.4030) and higher Corr (0.7308 vs.\ 0.6570). This demonstrates that explicitly modeling the relative utility of nonverbal experts enables more effective utilization of complementary modalities when they are sufficiently informative.

\subsection{Ablation Study}

Table~\ref{tab:unified_ablations} further reports unified ablations for three core components to validate the effectiveness of our UAER: Modality-Wise Probabilistic Experts (MPE), Utility-Aware Router (UAR), and Preference-to-Fusion Calibration (PFC).

\noindent\textbf{Effect of Modality-Group Probabilistic Experts.}
For MPE block, we mainly evaluate the effect of text and nonverbal expert predictions, including the aleatoric and epistemic variances, the absolute prediction gap, and polarity-conflict indicator. Removing $\hat{y}$ (i.e.\ w/o $\hat{y}$) consistently weakens both regression and classification, showing that the expert predictions provide the primary evidence for estimating their relative utility. Removing either uncertainty type (i.e., w/o $v^{ale}$ and w/o $v^{epi}$) causes a larger degradation on CH-SIMS than on CMU-MOSEI, while removing both (i.e., w/o $v^{ale/epi}$) produces the weakest MPE variant on CH-SIMS. Uncertainty is therefore useful but its contribution depends on the dataset. Removing disagreement (w/o disagr.) has a smaller effect, indicating that it refines routing decisions but cannot replace the prediction and uncertainty evidence. Further routing quality analysis of these ablations are provided in the supplementary material.

\noindent\textbf{Effect of Utility-Aware Router.}
We investigate the formulation and construction of relative-utility supervision for the UAR module, with results summarized in Table~\ref{tab:unified_ablations}. The variant without sample-wise utility (w/o utility) randomly shuffles $r_n$ over training samples while maintaining its marginal distribution and breaking sample-level correspondence, leading to the most severe performance drop on CH-SIMS and degraded all metrics on CMU-MOSEI. This confirms the router learns beyond dataset-level expert preferences. Hard supervision (w/ hard uti.) replaces soft targets with $\tilde{r}_n=\mathbf{1}(r_n>0.5)$ and discards tied samples; it performs comparably to the full model yet remains persistently worse, demonstrating the soft win fraction preserves valuable pairwise expert agreement information. The model without OOF (w/o OOF) computes $r_n$ on in-sample data and underperforms the full model across all metrics. Further comparison of direct task loss and magnitude-aware targets and quantification of the shift from OOF to final experts are provided in the supplementary material.

\noindent\textbf{Effect of Preference-to-Fusion Calibration.}
The PFC module enables preference calibration without retraining MPE or UAR. We design several variants: w/ fixed uses a validation-tuned constant weight, w/ mean fixes $w=0.5$, w/o $s$ removes learnable scaling while keeping the preference-weight mapping, w/o $w$ directly sets $w=p$, and w/o PFC adopts $w=p$ alongside $s=1$. The two constant-weight variants fall short of the full model, proving static weights fail to capture sample-wise expert complementarity. Directly assigning $w=p$ also hurts performance, especially CMU-MOSEI correlation. This validates that raw preference scores cannot serve as optimal regression weights. Performance declines further upon discarding output scaling or the entire calibration branch, indicating preference mapping and output scaling deliver complementary adjustments.

\begin{table}[t]
\centering
\small
\setlength{\tabcolsep}{2pt}
\begin{tabular}{ccc|cccccc}
\toprule
\multicolumn{3}{c}{Modality} & \multicolumn{6}{c}{Metrics} \\
\cmidrule(lr){1-3}\cmidrule(lr){4-9}
T & A & V & \multicolumn{2}{c}{CMU-MOSI} & \multicolumn{2}{c}{CMU-MOSEI} & \multicolumn{2}{c}{CH-SIMS} \\
\cmidrule(lr){4-5}\cmidrule(lr){6-7}\cmidrule(lr){8-9}
& & & MAE$\downarrow$ & Acc-7$\uparrow$ & MAE$\downarrow$ & Acc-7$\uparrow$ & MAE$\downarrow$ & Acc-3$\uparrow$ \\
\midrule
$\checkmark$ &              &              & 0.6882 & 47.19 & 0.5187 & 54.26 & 0.4194 & 65.65 \\
             & $\checkmark$ &              & 1.3211 & 20.55 & 0.7093 & 44.48 & 0.4981 & 56.02 \\
             &              & $\checkmark$ & 1.4463 & 16.47 & 0.7977 & 42.35 & 0.4928 & 58.42 \\
\midrule
$\checkmark$ & $\checkmark$ &              & \textbf{0.6786} & 47.50 & 0.5116 & 54.84 & 0.3967 & 66.30 \\
$\checkmark$ &              & $\checkmark$ & 0.6860 & 47.23 & 0.5121 & 55.29 & 0.3717 & 71.12 \\
             & $\checkmark$ & $\checkmark$ & 1.2971 & 19.53 & 0.7026 & 45.23 & 0.4259 & 63.24 \\
\midrule
$\checkmark$ & $\checkmark$ & $\checkmark$ & 0.6817 & \textbf{47.52} & \textbf{0.5079} & \textbf{55.76} & \textbf{0.3503} & \textbf{71.99} \\
\bottomrule
\end{tabular}
\caption{Modality-composition ablations on CMU-MOSI, CMU-MOSEI, and CH-SIMS.}
\label{tab:modality_composition}
\end{table}
\noindent\textbf{Effect of Modality Composition.}
Table~\ref{tab:modality_composition} compares variants trained separately with different modality compositions. Text achieves the best unimodal performance across all datasets, acting as the dominant carrier of sentiment semantics. T+A+V obtains optimal overall results on CMU-MOSEI and CH-SIMS, as well as the highest CMU-MOSI Acc-7; T+A yields marginally better CMU-MOSI MAE. The pronounced improvement on CH-SIMS reveals that utility-aware routing leverages informative nonverbal cues, reducing MAE substantially from 0.4194 (T) to 0.3503 (T+A+V). Full modality results are provided in the supplementary material.

\begin{figure}[t]
\centering
\includegraphics[width=0.8\columnwidth]{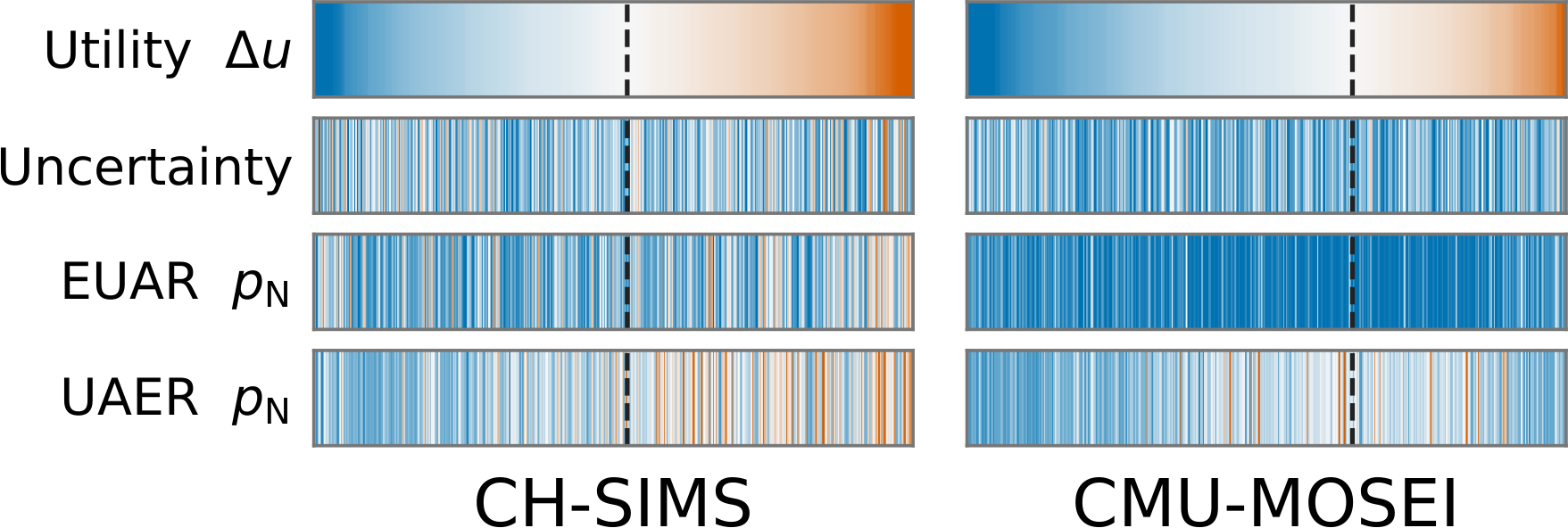}
\caption{Sample-wise routing performance on CH-SIMS (left) and CMU-MOSEI (right). Samples are ordered by realized relative utility $\Delta u$. Blue and orange denote higher realized utility for the text and nonverbal experts, respectively. CMU-MOSEI is subsampled to match the number of displayed CH-SIMS instances}
\label{fig:samplewise_routing_alignment}
\end{figure}
\subsection{Visualization Analysis}
\noindent\textbf{Sample-Wise Routing Performance.}
Fig.~\ref{fig:samplewise_routing_alignment} contrasts UAER with an EUAR-style uncertainty router~\cite{gao2024enhanced}. Both share identical frozen experts and router inputs, yet the baseline prioritizes experts with lower uncertainty rather than optimizing relative utility. Sorting samples by the actual utility margin $\Delta u=|\hat{y}_t-y|-|\hat{y}_n-y|$, we observe aleatoric uncertainty fails to align with the shift from text-favored to nonverbal-favored samples, and the uncertainty-driven router retains a strong bias toward text. On CMU-MOSEI, where text yields lower uncertainty for most samples, the EUAR-style router nearly always favors the text expert and cannot utilize nonverbal complementary signals. By comparison, UAER adjusts preferences coherently with realized utility. This demonstrates uncertainty serves as helpful signal but cannot directly replace sample-wise expert utility. The supplementary material reports the matched routers' ranking and selection metrics.
\begin{figure}[t]
	\centering
	\begin{minipage}[t]{0.46\linewidth}
		\centering
		\includegraphics[width=\linewidth]{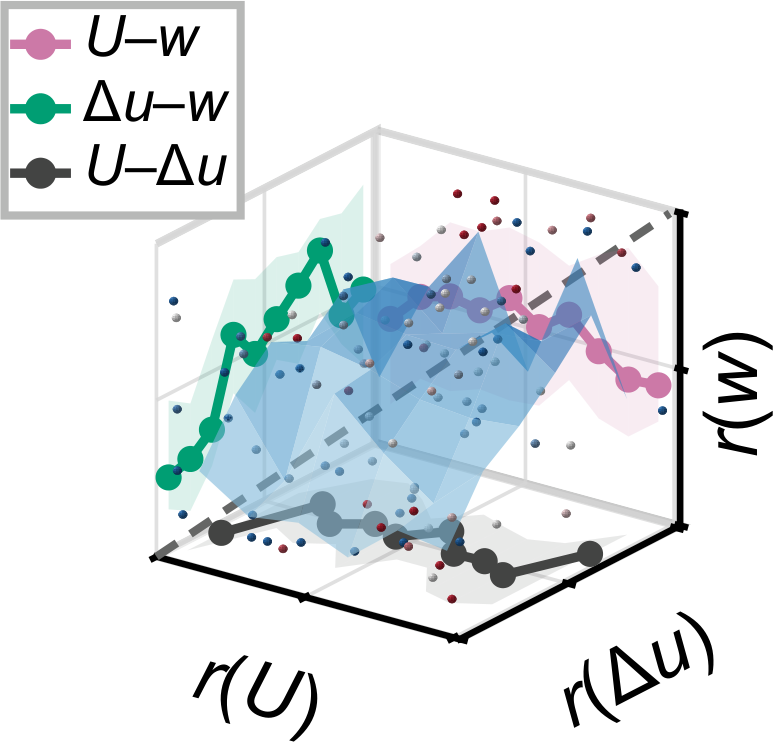}
		\centerline{(a) CH-SIMS}
	\end{minipage}
	\hfill
	\begin{minipage}[t]{0.46\linewidth}
		\centering
		\includegraphics[width=\linewidth]{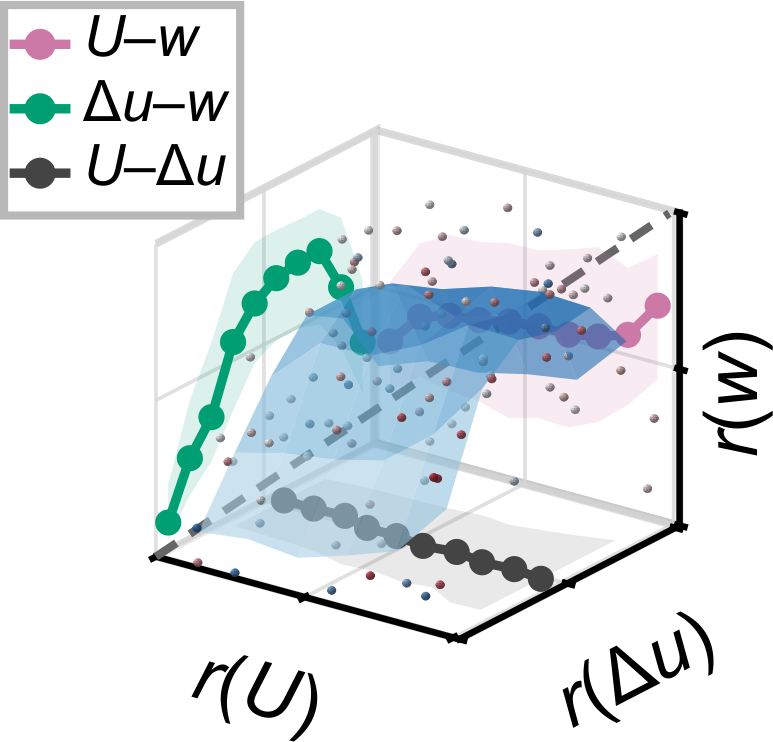}
		\centerline{(b) CMU-MOSEI}
	\end{minipage}
\caption{Separation of uncertainty, realized utility, and calibrated fusion weight. The axes report percentile ranks of $U=\log(v_t^{\mathrm{tot}}/v_n^{\mathrm{tot}})$, $\Delta u=|\hat{y}_t-y|-|\hat{y}_n-y|$, and $w$, with larger values favoring the Nonverbal-Expert. The surface and trends use all test samples, while the spheres show a fixed 100-sample subset.}
\label{fig:quantity_separation_3d}
\end{figure}
\noindent\textbf{Analysis of Uncertainty, Utility, and Fusion Weight.}
On both datasets, the fusion weight varies more consistently with realized utility than with uncertainty (Figure~\ref{fig:quantity_separation_3d}). Its relationship with utility is positive but nonlinear, consistent with using uncertainty as a routing cue and calibrating learned preferences into fusion weights. The supplementary material reports rank correlations and bootstrap intervals.

\section{Conclusion}  
  In this work, we propose Utility-aware Adaptive Expert Routing (UAER), which disentangles predictive uncertainty, relative utility, and fusion weights for adaptive multimodal sentiment analysis. Separate text and nonverbal probabilistic experts output sentiment predictions and uncertainty estimates as auxiliary routing evidence, not a direct proxy for prediction quality. We train the router to identify the expert with lower expected task loss using relative-utility supervision targets from out-of-fold cross-fitting, reducing the in-sample optimistic bias prevalent in standard supervised training. A learned expert preference merely identifies the better-suited expert for each sample and cannot alone determine its contribution magnitude in the final fusion. Our preference-to-fusion calibration converts these preference scores into properly scaled fusion weights while preserving their learned rank order. Evaluations on CMU-MOSI, CMU-MOSEI, and CH-SIMS show UAER achieves competitive MAE and correlation results. Ablations and routing analyses validate a core adaptive-fusion principle: predictive uncertainty supports expert evaluation, relative utility enables sample-wise expert preference learning, and validation-based calibration converts these preferences into effective fusion coefficients.

\clearpage
\twocolumn[
\begin{@twocolumnfalse}
	\centering
	\vspace{2em}
	{\LARGE\bfseries Supplementary Material}
	\par
	\vspace{3em}
\end{@twocolumnfalse}
]
%
%
%
%
%



\section{Experiment Settings}

\subsection{Datasets and Feature Extraction}
For CMU-MOSI, CMU-MOSEI and CH-SIMS datasets, the official partitions are implemented throughout all comparisons and ablations. Specifically, the official train/validation/test sizes are 1,282/229/686 for CMU-MOSI, 16,304/1,865/4,652 for CMU-MOSEI, and 1,368/456/457 for CH-SIMS. For feature extraction tools, CMU-MOSI and CMU-MOSEI use bert-base-uncased for text, COVAREP for audio, and FACET for vision; CH-SIMS uses bert-base-chinese, openSMILE, and OpenFace, respectively. The input dimensions are summarized in Table~\ref{tab:supp_data_config}. Audio and visual frames are mean-pooled within their corresponding intervals aligned by text tokens, empty intervals are zero-filled and masked, and normalization statistics are utilized only from the training samples.

\begin{table}[h]
\centering
\small
\setlength{\tabcolsep}{8.0pt}
\begin{tabular}{lccc}
\toprule
Dataset & Text & Audio & Vision \\
\midrule
CMU-MOSI & 768 & 74 & 35 \\
CMU-MOSEI & 768 & 74 & 35 \\
CH-SIMS & 768 & 25 & 177 \\
\bottomrule
\end{tabular}
\caption{Input feature dimensions for the three modalities.}
\label{tab:supp_data_config}
\end{table}

\subsection{Training Settings for MPE}
In this section, we provide the detailed training configurations of our proposed MPE. The text expert uses the BERT pooler representation followed by separate Gaussian mean and log-variance heads. The nonverbal expert independently projects the acoustic and visual sequences, concatenates their token-aligned representations, and applies a two-layer Transformer with hidden size 256, four attention heads, dropout 0.1, and attention pooling. All experts are optimized with AdamW using a linear schedule with a warmup ratio of 0.06 and gradient clipping at 1.0. Other dataset-specific objectives and training hyperparameters are summarized in Table~\ref{tab:supp_expert_config}.

\begin{table}[h]
\centering
\small
\setlength{\tabcolsep}{2.7pt}
\renewcommand{\arraystretch}{1.08}
\resizebox{\columnwidth}{!}{%
\begin{tabular}{@{}lccc@{}}
\toprule
Configuration & CMU-MOSI & CMU-MOSEI & CH-SIMS \\
\midrule
Text $\lambda_{\mathrm{nll}}$ & 1 & 0.2 & 0.2 \\
Nonverbal $\lambda_{\mathrm{nll}}$ & 0.2 & 0.2 & 0.2 \\
Text dropout & 0.4 & 0.1 & 0.1 \\
\midrule
Text learning rate &
\(2\times10^{-5}\) & \(2\times10^{-5}\) & \(2\times10^{-5}\) \\
Nonverbal learning rate &
\(1\times10^{-4}\) & \(1\times10^{-4}\) & \(1\times10^{-4}\) \\
Text weight decay &
0.05 & 0.01 & 0.01 \\
Nonverbal weight decay &
0.01 & 0.01 & 0.01 \\
Text batch size &
8 & 32 & 32 \\
Nonverbal batch size &
32 & 32 & 32 \\
Maximum epochs &
30  & 20  & 20  \\
Patience &
5 & 5 & 8 \\
\bottomrule
\end{tabular}
}
\caption{Dataset-specific objectives and training configurations of the modality-group probabilistic experts.}
\label{tab:supp_expert_config}
\end{table}

\subsection{Training Settings for UAR} 
Table~\ref{tab:supp_router_config} reports the detailed training configuration of UAR. Each reported prediction averages five routers trained with seeds 42--46. The router input is standardized using OOF training statistics. Its two hidden layers consist of LayerNorm, GELU activations, dropout, and sigmoid, producing the nonverbal preference score $p$. Router checkpoints are selected by validation preference loss, and PFC is fit separately for each router on validation data. Inference uses only the expert outputs and their derived features. Test labels are only used for post-hoc routing evaluation and final metrics.

\begin{table}[h]
\centering
\small
\setlength{\tabcolsep}{4.0pt}
\begin{tabular*}{0.7\columnwidth}{@{\extracolsep{\fill}}ll@{}}
\toprule
Configuration & Value \\
\midrule
OOF folds & 5 \\
Hidden dimension / layers & 64 / 2 \\
Dropout & 0.1 \\
Learning rate & \(1\times10^{-3}\) \\
Weight decay &  \(1\times10^{-4}\) \\
Batch size & 64  \\
Maximum epochs & 100 \\
Early-stopping patience & 12 \\
Tie tolerance \(\epsilon\) & \(1\times10^{-4}\) \\
\bottomrule
\end{tabular*}
\caption{Configuration of the final UAR training.}
\label{tab:supp_router_config}
\end{table}

\subsection{Training and Inference Budget}
Each expert group uses $S_g=5$ seeds. Five-fold cross-fitting entails $5 \times 2 \times 5=50$ expert fits per dataset to generate OOF outputs, followed by ten full-training-set expert fits and five router fits. Inference uses the ten final experts and the five routers. Per-instance predictions are averaged after calibrating each router separately. The parameter counts are reported below.

\begin{table}[h]
\centering
\small
\setlength{\tabcolsep}{4pt}
\begin{tabular}{lrr}
\toprule
Inference component & CH-SIMS & CMU-MOSEI \\
\midrule
Text expert (each) & 102,269,186 & 109,483,778 \\
Nonverbal expert (each) & 1,988,611 & 1,988,611 \\
Five routers & 24,085 & 24,085 \\
PFC fitted scalars & 15 & 15 \\
Total, including PFC & 521,313,085 & 557,386,045 \\
\bottomrule
\end{tabular}
\caption{Parameter counts and fitted scalar counts at inference. Each router has 4,817 parameters and each PFC has three fitted scalars.}
\label{tab:supp_budget}
\end{table}

Averaging predictions across expert and router seeds reduces sensitivity to individual initializations. The bootstrap intervals in this supplement resample paired test examples and characterize differences between fixed prediction sets. Independent end-to-end retraining would additionally vary the trained experts and potentially the fold partition.

\section{More Ablations and Analyses}

\subsection{Routing Metrics in UAR}
The following analyses evaluate whether $p$ identifies relative expert utility, rather than only whether the final sentiment prediction is accurate. For sample $i$, let $e_{g,i}=|\hat y_{g,i}-y_i|$ denote the error of expert $g\in\{t,n\}$, $z_i=\mathbf{1}(e_{n,i}<e_{t,i})$ denote a nonverbal win, and $a_i=\mathbf{1}(p_i\geq 0.5)$ denote the router's binary selection of the nonverbal expert. Let $N_+=\sum_i z_i$, $N_-=N-N_+$, and $\phi_{ij}=\mathbf{1}(p_i>p_j)+\tfrac{1}{2}\mathbf{1}(p_i=p_j)$. AUROC measures positive--negative ranking quality:
\[
\operatorname{AUROC}=\frac{1}{N_+N_-}\sum_{i,j}z_i(1-z_j)\phi_{ij}.
\]
For AUPRC, let $p_{(1)}\geq\cdots\geq p_{(N)}$ denote the descending score order, $z_{(k)}$ its corresponding label, and $P_k=k^{-1}\sum_{m=1}^{k}z_{(m)}$ the precision among the top $k$ samples. The average-precision implementation used in our experiments is
\[
\operatorname{AUPRC}=\frac{1}{N_+}\sum_{k=1}^{N}z_{(k)}P_k.
\]
In the ablation and OOF tables, soft Brier measures agreement with the relative-utility target:
\[
\operatorname{Brier}_{\mathrm{soft}}=\frac{1}{N}\sum_{i=1}^{N}(p_i-r_{n,i})^2.
\]
In the matched uncertainty-only comparison, binary Brier instead uses the post-hoc winner:
\[
\operatorname{Brier}_{\mathrm{bin}}=\frac{1}{N}\sum_{i=1}^{N}(p_i-z_i)^2.
\]
Balanced accuracy averages the true-positive and true-negative rates, thereby accounting for unequal text/nonverbal win frequencies:
\[
\operatorname{Bal.Acc.}=\frac{1}{2}\left(\frac{\mathrm{TP}}{\mathrm{TP}+\mathrm{FN}}+\frac{\mathrm{TN}}{\mathrm{TN}+\mathrm{FP}}\right).
\]
Let $e_i^{\mathrm{sel}}=(1-a_i)e_{t,i}+a_i e_{n,i}$ denote the error of the expert selected by the router. Routing regret is its excess error relative to the post-hoc lower-error expert:
\[
\operatorname{Regret}=\frac{1}{N}\sum_{i=1}^{N}\left[e_i^{\mathrm{sel}}-\min(e_{t,i},e_{n,i})\right].
\]
These label-dependent diagnostics are used only for post-hoc analysis and never participate in training or calibration.

\subsection{Effect of MPE on Routing}

Table~\ref{tab:supp_mpe_routing} further complements MPE input ablation results with routing-quality metrics averaged over the five router seeds. The variant w/o $\hat{y}$ removes both expert predictions $(\hat{y}_t,\hat{y}_n)$; w/o $v^{\mathrm{ale}}$ and w/o $v^{\mathrm{epi}}$ remove the corresponding text--nonverbal uncertainty pair; w/o $v^{\mathrm{ale/epi}}$ removes both uncertainty types; and w/o disagr.\ removes the absolute prediction gap and polarity-conflict indicator. These results additionally support the paper's core claim: uncertainty supplies routing evidence depended on the characteristics of datasets rather than a universally reliable target.

\begin{table}[h]
\centering
\small
\setlength{\tabcolsep}{3.0pt}
\begin{tabular}{lcccc}
\toprule
\multicolumn{5}{c}{\textbf{CH-SIMS}} \\
\cmidrule(lr){1-5}
MPE variant & AUROC $\uparrow$ & AUPRC $\uparrow$ &
Brier $\downarrow$ & M-AUROC $\uparrow$ \\
\midrule
w/o $\hat{y}$ & 0.5732 & 0.5331 & 0.2471 & 0.5530 \\
w/o $v^{\mathrm{ale}}$ & 0.6343 & 0.5917 & 0.2386 & 0.5893 \\
w/o $v^{\mathrm{epi}}$ & 0.6231 & 0.5817 & 0.2405 & 0.5687 \\
w/o $v^{\mathrm{ale/epi}}$ & 0.6057 & 0.5867 & 0.2431 & 0.5415 \\
w/o disagr. & 0.6375 & 0.5885 & 0.2400 & 0.5848 \\
w/ all & \textbf{0.6475} & \textbf{0.5997} & \textbf{0.2359} & \textbf{0.5902} \\
\midrule
\multicolumn{5}{c}{\textbf{CMU-MOSEI}} \\
\cmidrule(lr){1-5}
MPE variant & AUROC $\uparrow$ & AUPRC $\uparrow$ &
Brier $\downarrow$ & M-AUROC $\uparrow$ \\
\midrule
w/o $\hat{y}$ & 0.5917 & 0.4425 & 0.2317 & 0.6041 \\
w/o $v^{\mathrm{ale}}$ & 0.6019 & 0.4499 & 0.2298 & \textbf{0.6155} \\
w/o $v^{\mathrm{epi}}$ & 0.6067 & 0.4565 & \textbf{0.2286} & 0.6099 \\
w/o $v^{\mathrm{ale/epi}}$ & 0.6083 & 0.4631 & 0.2299 & 0.6097 \\
w/o disagr. & 0.5992 & 0.4544 & 0.2307 & 0.6047 \\
w/ all & \textbf{0.6102} & \textbf{0.4652} & 0.2290 & 0.6148 \\
\bottomrule
\end{tabular}
\caption{Routing diagnostics for the MPE-input ablations. Values are means over five router seeds. M-AUROC denotes margin AUROC and measures whether the uncertainty margin identifies the lower-error expert.}
\label{tab:supp_mpe_routing}
\end{table}

\subsection{Effect of Utility Target on Routing}
Table~\ref{tab:supp_utility_target} reports routing diagnostics for the three utility-target variants. UAER uses the effective-Cartesian nonverbal win fraction $r_n$ as its soft target. The w/o utility variant permutes $r_n$ over training samples while preserving its marginal distribution, whereas w/ hard uti.\ uses $\widetilde r_n=\mathbf{1}(r_n>0.5)$ and excludes ties. Together with the downstream prediction metrics, these results support a general yet not absolutely consistent advantage of our proposed soft relative utility estimation for routing performance.

\begin{table}[h]
\centering
\small
\setlength{\tabcolsep}{2.0pt}
\begin{tabular*}{\columnwidth}{@{\extracolsep{\fill}}lcccccc@{}}
\toprule
&
\multicolumn{3}{c}{\textbf{CH-SIMS}} &
\multicolumn{3}{c}{\textbf{CMU-MOSEI}} \\
\cmidrule(lr){2-4}\cmidrule(lr){5-7}
Metric & UAER & \shortstack{w/o\\utility} & \shortstack{w/ \\hard uti.} &
UAER & \shortstack{w/o\\utility} & \shortstack{w/\\ hard uti.} \\
\midrule
AUROC $\uparrow$ & \textbf{0.6475} & 0.5941 & 0.6205 &
\textbf{0.6102} & 0.5207 & 0.5995 \\
AUPRC $\uparrow$ & \textbf{0.5997} & 0.5445 & 0.5613 &
\textbf{0.4652} & 0.3971 & 0.4523 \\
Brier $\downarrow$ & \textbf{0.2359} & 0.2498 & 0.2446 &
\textbf{0.2290} & 0.2376 & 0.2310 \\
Selector Acc. $\uparrow$ & \textbf{0.5864} & 0.5230 & 0.5580 &
0.6073 & \textbf{0.6105} & 0.6071 \\
Regret $\downarrow$ & \textbf{0.1409} & 0.1813 & 0.1547 &
0.1357 & \textbf{0.1346} & 0.1357 \\
\bottomrule
\end{tabular*}
\caption{Routing diagnostics for relative-utility target ablations.  The metrics are computed from the ensemble preference score before PFC.}
\label{tab:supp_utility_target}
\end{table}

\subsection{Direct Task Loss}
For direct task-loss supervision, \ref{tab:supp_taskloss} retain the frozen experts, OOF router inputs, and calibration protocol, and train the router using MAE or Huber loss on the fused prediction.

\begin{table}[h]
\centering
\small
\setlength{\tabcolsep}{3pt}
\begin{tabular}{llrl}
\toprule
Dataset & Objective & MAE & $\Delta$MAE [95\% CI] \\
\midrule
CH-SIMS & Utility & 0.3503 & -- \\
 & $\mathcal{L}_{MAE}$ & 0.3849 & $0.0346\;[0.0318,0.0374]$ \\
 & $\mathcal{L}_{Huber}$ & 0.3792 & $0.0289\;[.0256,0.0322]$ \\
CMU-MOSEI & Utility & 0.5078 & -- \\
 & $\mathcal{L}_{MAE}$ & 0.5104 & $0.0026\;[-0.0017,0.0069]$ \\
 & $\mathcal{L}_{Huber}$ & 0.5205 & $0.0127\;[0.0117,0.0136]$ \\
\bottomrule
\end{tabular}
\caption{Task-loss controls. Differences are variant minus utility. Percentile intervals use 5,000 paired clip resamples from the aligned prediction exports. Each reference uses the predictions paired within its comparison.}
\label{tab:supp_taskloss}
\end{table}

\subsection{Magnitude-Aware Loss}
The magnitude-aware target is $\sigma(d/\tau)$, where $d$ is the mean seed-wise text absolute error minus the mean seed-wise nonverbal absolute error, and $\tau$ is the median $|d|$ on the OOF training examples (0.230212 on CH-SIMS and 0.294057 on CMU-MOSEI). The router uses BCE with this soft target, with the remaining pipeline held fixed. At test time it predicts preference from its inputs. Table~\ref{tab:supp_margin} shows a small MAE decrease on CH-SIMS and an increase on CMU-MOSEI. Using 10,000 paired bootstrap resamples of test examples, the 95\% CI for $\Delta$MAE spans zero on CH-SIMS ($[-0.0050,0.0013]$) and lies above zero on CMU-MOSEI ($[0.0004,0.0014]$).

\begin{table}[h]
\centering
\small
\setlength{\tabcolsep}{4pt}
\begin{tabular}{lrrl}
\toprule
Dataset & UAER & Magnitude & $\Delta$MAE \\
\midrule
CH-SIMS & 0.3503 & 0.3484 & $-0.0019$ \\
CMU-MOSEI & 0.5079 & 0.5088 & $0.0009$ \\
\bottomrule
\end{tabular}
\caption{Magnitude-aware target. $\Delta$MAE is Magnitude minus UAER.}
\label{tab:supp_margin}
\end{table}

\subsection{OOF $\textit{vs.}$ In-Sample Utility Supervision}
Table~\ref{tab:supp_oof_control} compares routers that differ only in the predictions used to construct $r_n$, reporting two final-prediction metrics and two routing metrics. UAER uses OOF predictions from fold experts that did not observe the evaluated training sample, whereas w/o OOF uses in-sample predictions from experts fitted on that sample. All other router and PFC settings remain matched. MAE measures the mean absolute prediction error, while Corr measures the linear association between the final predictions and sentiment labels. AUROC measures how well $p$ ranks samples according to the post-hoc lower-error expert, and Brier measures the squared deviation of $p$ from the soft relative-utility target $r_n$. This distinct routing performance motivates us to use OOF primarily to reduce optimistic utility supervision.

\begin{table}[h]
\centering
\small
\setlength{\tabcolsep}{2.5pt}
\begin{tabular*}{0.9\columnwidth}{@{\extracolsep{\fill}}lcccc@{}}
\toprule
& \multicolumn{2}{c}{\textbf{CH-SIMS}} &
\multicolumn{2}{c}{\textbf{CMU-MOSEI}} \\
\cmidrule(lr){2-3}\cmidrule(lr){4-5}
Metric & UAER & w/o OOF & UAER & w/o OOF \\
\midrule
MAE $\downarrow$ & \textbf{0.3503} & 0.3581 &
\textbf{0.5079} & 0.5089 \\
Corr $\uparrow$ & \textbf{0.7308} & 0.7295 &
\textbf{0.7943} & 0.7934 \\
AUROC $\uparrow$ & \textbf{0.6475} & 0.5623 &
\textbf{0.6067} & 0.5879 \\
Brier $\downarrow$ & \textbf{0.2359} & 0.2580 &
\textbf{0.2290} & 0.2706 \\
\bottomrule
\end{tabular*}
\caption{Matched comparison of UAER and w/o OOF. AUROC and Brier evaluate the raw preference score; MAE and Corr evaluate the final calibrated prediction.}
\label{tab:supp_oof_control}
\end{table}
\begin{table}[h]
	\centering
	\small
	\setlength{\tabcolsep}{3.0pt}
	\begin{tabular}{lcc}
		\toprule
		Metric & CH-SIMS & CMU-MOSEI \\
		\midrule
		Winner agreement (\%) & 63.84 & 74.74 \\
		Soft-target MAE & 0.2748 & 0.1972 \\
		Mean feature shift & 0.3028 & 0.1818 \\
		Paired mean $|\Delta\mathbf{g}|$ & 0.7646 & 0.4964 \\
		Test distance: OOF / full & 0.1784 / 0.3151 & 0.1101 / 0.1347 \\
		OOF/full score correlation & 0.1979 & 0.5800 \\
		\bottomrule
	\end{tabular}
	\caption{OOF-to-final-expert shift diagnostics based on paired OOF and final experts.}
	\label{tab:supp_oof_shift}
\end{table}

\subsection{OOF-to-Final-Expert Shift}
UAER constructs relative-utility supervision from OOF expert predictions, while final predictions use experts trained on the complete training split. We examine the resulting shift by evaluating the same training samples with both expert sets.  Table~\ref{tab:supp_oof_shift} reports target and feature changes.  Winner agreement is the percentage of samples for which OOF and final experts identify the same lower-loss expert. Soft-target MAE is the absolute difference between their relative-utility targets. Mean feature shift and paired mean $|\Delta\mathbf{g}|$ are normalized by OOF standard deviations. Test distance is the normalized Wasserstein distance from the official test features to the OOF or full-data training-feature distribution.

It is clear that cross-fitting prevents the overly optimistic estimation, but it does not make fold and final experts identical. Nevertheless, the official test distribution is closer to OOF training features on both datasets, which alleviates the out-of-distribution problem to some extent. Together with Table~\ref{tab:supp_oof_control}, these results support a bounded conclusion: OOF supervision better approximates unseen expert behavior, while a inevitable fold-to-final-expert shift remains.

\begin{table*}[t]
	\centering
	\small
	\setlength{\tabcolsep}{1.5pt}
	\begin{tabular}{ccc|cccccc|cccccc}
		\toprule
		\multicolumn{3}{c|}{\textbf{Modality}} &
		\multicolumn{6}{c|}{\textbf{CMU-MOSI}} &
		\multicolumn{6}{c}{\textbf{CMU-MOSEI}} \\
		\cmidrule(lr){1-3}\cmidrule(lr){4-9}\cmidrule(lr){10-15}
		T & A & V &
		MAE $\downarrow$ & Corr $\uparrow$ & Acc-7 $\uparrow$ & Acc-5 $\uparrow$ & Acc-2 $\uparrow$ & F1 $\uparrow$ &
		MAE $\downarrow$ & Corr $\uparrow$ & Acc-7 $\uparrow$ & Acc-5 $\uparrow$ & Acc-2 $\uparrow$ & F1 $\uparrow$ \\
		\midrule
		\(\checkmark\) & & &
		0.6882 & 0.8137 & 47.19 & 54.66 & 82.80 / 84.60 & 82.76 / 84.62 &
		0.5187 & 0.7843 & 54.26 & 55.89 & 82.65 / 86.26 & 83.09 / 86.24 \\
		& \(\checkmark\) & &
		1.3211 & 0.3337 & 20.55 & 21.14 & 61.66 / 61.43 & 61.03 / 60.94 &
		0.7093 & 0.5450 & 44.48 & 44.78 & 73.84 / 74.72 & 73.95 / 74.06 \\
		& & \(\checkmark\) &
		1.4463 & 0.1073 & 16.47 & 16.47 & 49.27 / 48.63 & 46.56 / 45.97 &
		0.7977 & 0.3246 & 42.35 & 42.35 & 68.25 / 66.57 & 67.26 / 64.41 \\
		\midrule
		\(\checkmark\) & \(\checkmark\) & &
		\textbf{0.6786} & \textbf{0.8190} & 47.50 & 52.62 & \textbf{83.24} / \textbf{84.76} & \textbf{83.22} / \textbf{84.78} &
		0.5116 & 0.7914 & 54.84 & 56.30 & 82.87 / 86.56 & 83.27 / 86.51 \\
		\(\checkmark\) & & \(\checkmark\) &
		0.6860 & 0.8133 & 47.23 & 52.92 & 82.65 / 84.30 & 82.63 / 84.32 &
		0.5121 & 0.7896 & 55.29 & 56.75 & 83.13 / 86.51 & 83.47 / 86.43 \\
		& \(\checkmark\) & \(\checkmark\) &
		1.2971 & 0.3473 & 19.53 & 19.53 & 62.83 / 63.26 & 62.91 / 63.46 &
		0.7026 & 0.5585 & 45.23 & 45.44 & 75.04 / 76.10 & 75.06 / 75.39 \\
		\midrule
		\(\checkmark\) & \(\checkmark\) & \(\checkmark\) &
		0.6817 & 0.8147 & \textbf{47.52} & 53.50 & 82.65 / 84.60 & 82.58 / 84.59 &
		\textbf{0.5079} & \textbf{0.7943} & \textbf{55.76} & \textbf{57.27} &
		\textbf{83.53} / \textbf{87.11} & \textbf{83.89} / \textbf{87.05} \\
		\bottomrule
	\end{tabular}
	\caption{Complete modality-composition results on CMU-MOSI and CMU-MOSEI. Acc-2 and F1 are reported as negative/non-negative\,/\,negative/positive.}
	\label{tab:supp_english_modalities}
\end{table*}
\subsection{Preference-to-Fusion Calibration Analysis}
PFC maps each router score through
\[
w=\operatorname{sigmoid}\!\left(a\,\operatorname{logit}(p)+b\right),
 \qquad a>0,
\]
and applies the positive output scale $s$ to the fused prediction.  The monotonicity constraint preserves the router's preference ordering; $a$ and $b$ adjust how strongly that preference becomes an operational fusion weight, and $s$ adjusts the regression magnitude. Table~\ref{tab:supp_pfc_params} summarizes the validation-fitted parameters across five router seeds. These results support that PFC does not learn a second notion of expert utility. It preserves preference order while adapting the magnitude of the nonverbal correction to the validation distribution.

\begin{table}[h]
\centering
\small
\setlength{\tabcolsep}{2.0pt}
\begin{tabular}{lcccc}
\toprule
Dataset  & $a$ & $b$ & $s$ \\
\midrule
CMU-MOSI &
$3.218{\pm}0.142$ & $-0.597{\pm}0.131$ & $1.033{\pm}0.002$ \\
CMU-MOSEI & 
$1.469{\pm}0.228$ & $-0.644{\pm}0.078$ & $1.012{\pm}0.004$ \\
CH-SIMS & 
$2.806{\pm}0.335$ & $0.392{\pm}0.276$ & $1.068{\pm}0.010$ \\
\bottomrule
\end{tabular}
\caption{Validation-fitted PFC parameters (mean $\pm$ sample standard deviation over five router seeds).}
\label{tab:supp_pfc_params}
\end{table}

\subsection{Modality Composition and Expert Grouping}
Tables~\ref{tab:supp_english_modalities} and~\ref{tab:supp_sims_modalities} further provide the more detailed results for different modality composition. T, A, and V are independently trained unimodal experts; A+V is the joint nonverbal expert; and combinations containing T use the same UAER routing protocol with the listed nonverbal modalities. Text remains the dominant modality whereas nonverbal modalities provide complementary information. These results also set a bounded role of UAER that it can exploit recoverable nonverbal evidence, but it cannot create complementarity that the modalities do not contain.

\begin{table}[t]
\centering
\small
\setlength{\tabcolsep}{2.0pt}
\begin{tabular}{ccc|cccccc}
\toprule
\multicolumn{3}{c|}{\textbf{Modality}} &
\multicolumn{6}{c}{\textbf{CH-SIMS}} \\
\cmidrule(lr){1-3}\cmidrule(lr){4-9}
T & A & V & MAE $\downarrow$ & Corr $\uparrow$ & Acc-5 $\uparrow$ &
Acc-3 $\uparrow$ & Acc-2 $\uparrow$ & F1 $\uparrow$ \\
\midrule
\(\checkmark\) & & &
0.4194 & 0.6022 & 41.36 & 65.65 & 77.90 & 78.05 \\
& \(\checkmark\) & &
0.4981 & 0.4304 & 29.98 & 56.02 & 69.37 & 68.57 \\
& & \(\checkmark\) &
0.4928 & 0.5055 & 25.82 & 58.42 & 75.27 & 74.67 \\
\midrule
\(\checkmark\) & \(\checkmark\) & &
0.3967 & 0.6370 & 43.76 & 66.30 & 77.68 & 77.85 \\
\(\checkmark\) & & \(\checkmark\) &
0.3717 & 0.6846 & \textbf{44.86} & 71.12 & 80.74 & 81.13 \\
& \(\checkmark\) & \(\checkmark\) &
0.4259 & 0.6064 & 34.57 & 63.24 & 76.15 & 75.86 \\
\midrule
\(\checkmark\) & \(\checkmark\) & \(\checkmark\) &
\textbf{0.3503} & \textbf{0.7308} & \textbf{44.86} &
\textbf{71.99} & \textbf{83.37} & \textbf{83.70} \\
\bottomrule
\end{tabular}
\caption{Complete modality-composition results on CH-SIMS.  Lower MAE and higher values of the other metrics are better.}
\label{tab:supp_sims_modalities}
\end{table}

\section{Quantitive Analysis of Visualization}

\subsection{Matched Uncertainty-Only Router}
Figure~\ref{fig:samplewise_routing_alignment} compares UAER with a matched EUAR-style uncertainty router. Both routers receive the same frozen expert predictions, uncertainty features, architecture, training budget, and seeds. They differ only in supervision: the EUAR-style uncertainty router favors the expert with lower uncertainty as the only supervisory signal, whereas UAER learns the OOF relative-utility target. Table~\ref{tab:supp_uncertainty_router} quantifies the detailed routing performance shown in the sample-wise visualization. On both datasets, utility supervision improves AUROC and reduces hard routing regret relative to uncertainty supervision. The comparison isolates the supervisory signal and is not an end-to-end reproduction of EUAR.

\begin{table}[t]
\centering
\small
\setlength{\tabcolsep}{2.5pt}
\begin{tabular*}{0.9\columnwidth}{@{\extracolsep{\fill}}lcccc@{}}
\toprule
&
\multicolumn{2}{c}{\textbf{CH-SIMS}} &
\multicolumn{2}{c}{\textbf{CMU-MOSEI}} \\
\cmidrule(lr){2-3}\cmidrule(lr){4-5}
Metric & Uncert.-only & UAER & Uncert.-only & UAER \\
\midrule
AUROC $\uparrow$ & 0.6250 & \textbf{0.6475} &
0.4822 & \textbf{0.6102} \\
AUPRC $\uparrow$ & 0.5700 & \textbf{0.5924} &
0.3943 & \textbf{0.4571} \\
Brier $\downarrow$ & 0.2507 & \textbf{0.2145} &
0.3403 & \textbf{0.2308} \\
Bal. Acc. $\uparrow$ & 0.5236 & \textbf{0.5748} &
0.5038 & \textbf{0.5123} \\
Regret $\downarrow$ & 0.1785 & \textbf{0.1409} &
0.1450 & \textbf{0.1357} \\
$\rho(p,\Delta u)$ $\uparrow$ & 0.0273 & \textbf{0.2864} &
$-0.0399$ & \textbf{0.3266} \\
\bottomrule
\end{tabular*}
\caption{Matched sample-wise routing comparison.  $\Delta u= |\hat y_t-y|-|\hat y_n-y|$ is positive when the nonverbal expert has lower realized absolute error.}
\label{tab:supp_uncertainty_router}
\end{table}

\subsection{Uncertainty, Utility, and Fusion Weight}
Table~\ref{tab:supp_quantity_stats} reports the statistics behind Figure~\ref{fig:quantity_separation_3d}. Uncertainty-based nonverbal reliability is oriented as
\[
U=\log\frac{v_t^{\mathrm{tot}}}{v_n^{\mathrm{tot}}},
\quad
\Delta u=|\hat y_t-y|-|\hat y_n-y|,    
\]
so larger values of both quantities favor the nonverbal expert.

\begin{table}[t]
\centering
\small
\setlength{\tabcolsep}{2.4pt}
\begin{tabular}{lcc}
\toprule
Metric & CH-SIMS & CMU-MOSEI \\
\midrule
$\rho(U,\Delta u)$ & 0.073 $[-0.019,0.165]$ & $-0.016$ $[-0.046,0.012]$ \\
$\rho(U,w)$ & 0.105 $[0.013,0.189]$ & 0.224 $[0.198,0.249]$ \\
$\rho(\Delta u,w)$ & 0.287 $[0.193,0.376]$ & 0.327 $[0.297,0.356]$ \\
$\rho(p,w)$ & 0.9999 & 0.9999 \\
Mean $p$ & 0.430 & 0.392 \\
Mean $w$ & 0.418 & 0.227 \\
\bottomrule
\end{tabular}
\caption{Spearman correlations with bootstrap 95\% intervals, together with mean nonverbal preference and fusion weight.}
\label{tab:supp_quantity_stats}
\end{table}

The plotted axes are empirical percentile ranks in Fig.~\ref{fig:quantity_separation_3d}, but the correlations in Table~\ref{tab:supp_quantity_stats} are computed from the original sample-level quantities. The intervals use 2,000 aligned-sample bootstrap resamples. These statistics further support the core claim that uncertainty, utility, and fusion weight should not be used as interchangeable quantities.


\bibliography{aaai2027}


\end{document}